\def\ARXIVPREPRINT{1}
\ifdefined\ARXIVPREPRINT
  \documentclass[sigconf]{acmart}
\else
  \documentclass[sigconf,anonymous,review]{acmart}
\fi

\setcopyright{none}
\renewcommand\footnotetextcopyrightpermission[1]{}

\usepackage{booktabs}
\usepackage{amsmath}
\usepackage{xcolor}
\usepackage{xspace}
\usepackage{enumitem}
\usepackage{graphicx}
\usepackage{float}
\usepackage{tikz}
\usetikzlibrary{arrows.meta,calc,fit,positioning}

\newcommand{\system}{EvoSkillQA\xspace}

\ifdefined\ARXIVPREPRINT
  \newcommand{\provider}{Alibaba Cloud\xspace}
  \acmConference[Preprint]{Preprint}{2026}{}
  \acmYear{2026}
  \copyrightyear{2026}
\else
  \newcommand{\provider}{Alibaba Cloud\xspace}
  \acmConference[WSDM '27]{Proceedings of the 20th ACM International Conference
  on Web Search and Data Mining}{February 15--19, 2027}{Hong Kong, China}
  \acmYear{2027}
  \copyrightyear{2027}
\fi

\begin{document}
\setlength{\emergencystretch}{1.5em}

\title{\system: Failure-Driven, Regression-Gated Evolution of Web
Question Answering Skill Libraries}

\ifdefined\ARXIVPREPRINT
  \author{Wei Yuan}
  \authornote{Corresponding author.}
  \affiliation{%
    \institution{Alibaba Cloud Computing}
    \country{China}}
  \email{qingwei.yw@alibaba-inc.com}

  \author{Luoxuan Weng}
  \affiliation{%
    \institution{Alibaba Cloud Computing}
    \country{China}}
  \email{wengluoxuan.wlx@alibaba-inc.com}

  \author{Qianghuai Jia}
  \affiliation{%
    \institution{Alibaba Cloud Computing}
    \country{China}}
  \email{qianghuai.jqh@alibaba-inc.com}

  \author{Feng Gu}
  \affiliation{%
    \institution{Alibaba Cloud Computing}
    \country{China}}
  \email{gufeng.gu@alibaba-inc.com}

  \author{Longyue Wang}
  \affiliation{%
    \institution{Alibaba Cloud Computing}
    \country{China}}
  \email{wanglongyue.wly@alibaba-inc.com}

  \author{Weihua Luo}
  \affiliation{%
    \institution{Alibaba Cloud Computing}
    \country{China}}
  \email{weihua.luowh@alibaba-inc.com}
\else
\fi

\begin{abstract}
Skill libraries let web question-answering agents reuse routing, retrieval,
and answer behavior, but an accepted edit becomes shared state, risking
historical regression and cross-skill interference. We therefore formulate
persistent skill evolution as \emph{failure-to-change control}: a failure may
trigger a change proposal but cannot authorize admission. To address this
problem, we introduce \system, a failure-driven, regression-gated framework
with three stages: failure observation, candidate construction, and change
admission. For localized repairs, \system induces typed prescriptive and
prohibitive constraints; accumulated evidence may instead produce structural
proposals. For admission, each change is instantiated as an isolated candidate
library version and evaluated by replay over target, unseen-family cases
(held-out members of the trigger family), historical, cluster-adjacent, and
general cases, with coverage checks for structural proposals; only accepted
candidates are committed.

We evaluate \system on a 135-skill library built from 1,275,341 web-support
query occurrences from \provider; controlled experiments target 40
high-coverage skills. Across 120 matched repair tasks and three seeds,
target-only whole-skill rewriting repairs more triggers than \system (96.67\%
vs.\ 94.72\%), whereas \system raises overall replay pass from 88.35\% to
94.05\% and reduces historical regression from 10.58\% to 5.10\%. On a
400-query human-reviewed frozen benchmark, answer pass rises from 82.00\% to
94.00\% and hallucination falls from 5.00\% to 1.75\%. A separate time-isolated
20,000-query machine-evaluated audit, calibrated against the human benchmark,
shows pass increasing from 85.80\% to 90.22\% on 19,872 completed
Static--\system pairs. Finally, across three seeds on one fixed 160-event
stream, replay-gated evolution reaches 93.08\% frozen-test pass versus 88.08\%
without gating. Thus, failures motivate proposals, whereas replay evidence
determines admission.
\end{abstract}




\maketitle

\begin{figure}[t]
  \centering
  \includegraphics[width=\columnwidth]{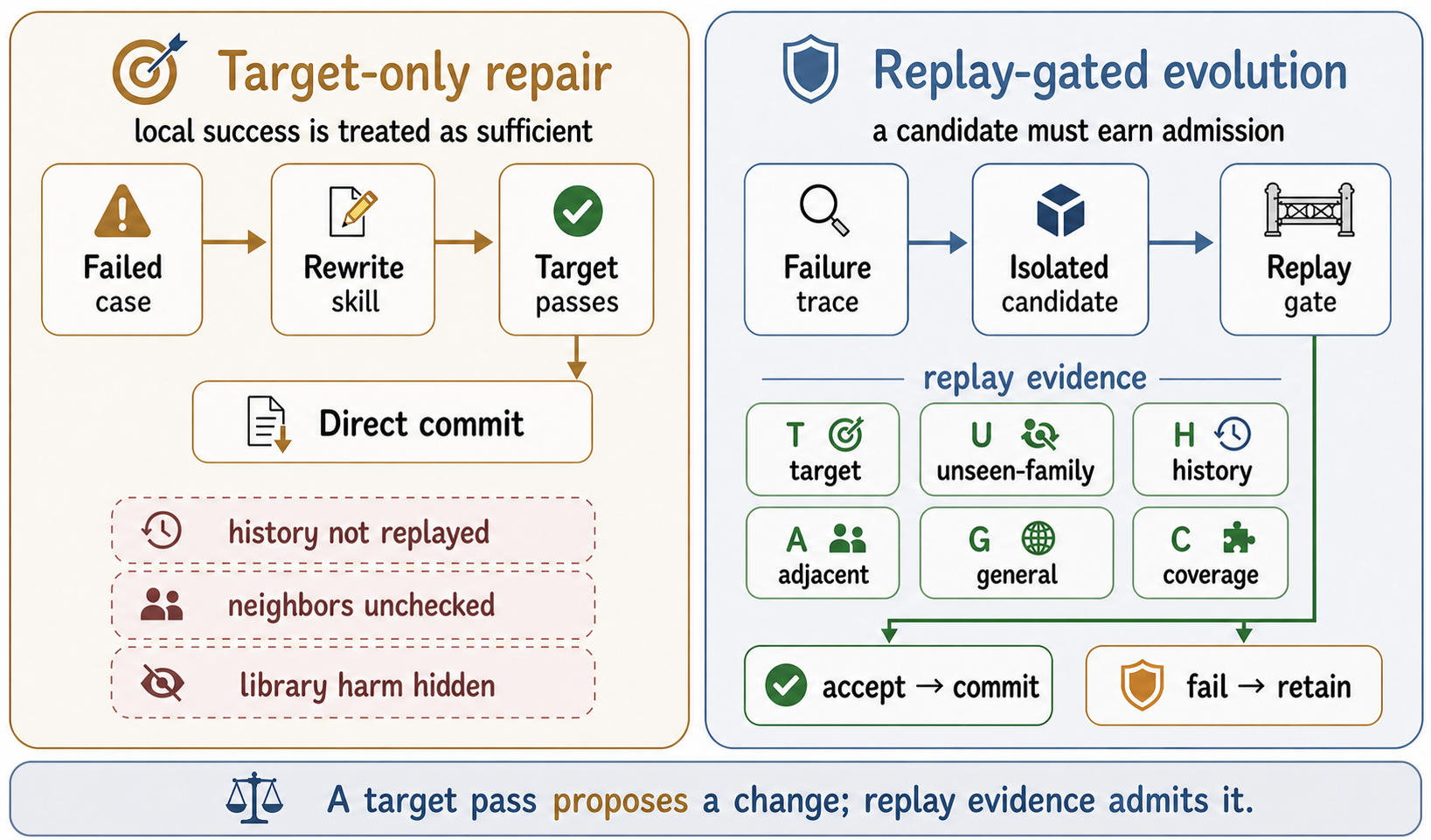}
  \caption{Target-only rewriting confuses a local fix with a safe library
  update. A failure motivates a typed local or structural proposal; \system
  admits the resulting candidate only after replay over target (T),
  unseen-family (U), history (H), cluster-adjacent (A), and general (G) cases.
  Structural proposals additionally require operation-specific checks (C).}
  \label{fig:motivation}
\end{figure}

\section{Introduction}

Large language model (LLM) agents increasingly rely on reusable \emph{skills}---modular
instructions, retrieval policies, tools, or programs for recurring tasks
\cite{yao2023react,schick2023toolformer,wang2023voyager,park2023generative}.
In routed web question answering (QA), such skills jointly control routing,
evidence retrieval, and answer generation. As user intents and web evidence
evolve, observed failures motivate library updates, but each accepted edit in
a shared skill library becomes persistent behavior for future queries.

Routed skill libraries are coupled systems. We call skills built from related
query clusters \emph{cluster-adjacent skills}. A routing edit can absorb queries
handled by a cluster-adjacent skill; a retrieval or generation edit can repair
one failure while weakening evidence or excluding valid answers elsewhere.
These effects arise with related query clusters and changing evidence quality
\cite{jeong2024adaptiverag,yan2024crag}. Thus, a patch that repairs the
triggering query may harm library quality, while creating a skill for every
outlier creates ambiguity and maintenance debt. Figure~\ref{fig:motivation}
illustrates this gap. Fine-grained RAG evaluation likewise separates evidence
quality from answer quality \cite{es2024ragas,ru2024ragchecker}, reinforcing the
need to evaluate more than the revised answer to the triggering query.

We formulate this gap as a \emph{failure-to-change control} problem with two
decisions. \emph{Proposal} either selects one of six change
operations---update, create, split, merge, prune, or retire---or defers
candidate construction; \emph{admission} accepts, rejects, or defers an
instantiated candidate based on replay beyond the triggering failure.
For a localized update, success on the triggering query (the target) is
necessary but insufficient for admission. This differs from task-local
prompt-evolution objectives that select updates by performance on the optimized task
\cite{fernando2023promptbreeder,yuksekgonul2024textgrad}.

The problem is pronounced in industrial web support. We study a multilingual
technical-support QA system operated by \provider, where user queries concern
overlapping cloud products and fine-grained operational intents, and where the
supporting web evidence changes over time. The system routes each query to a
specialized skill, retrieves evidence from multiple sources, and generates an
evidence-grounded answer. Production failures provide valuable supervision,
but they are sparse and biased toward recent traffic. We therefore use a fixed
replay protocol to expose historical and cross-skill side effects before an
update becomes persistent behavior.

Prior work has shown how to optimize prompts
\cite{pryzant2023protegi}, discover and refine skills
\cite{wang2026skillx,zheng2025skillweaver,liu2026skillforge,
ma2026skillgen,gautam2026skillaxe}, route among large skill libraries
\cite{zheng2026skillrouter}, and organize lifecycle operations
\cite{pu2026skillops,li2026dynamicskills}. These studies establish that
execution feedback can construct and improve reusable agent behavior. Our
focus is the unresolved admission boundary in a routed production library: how
to turn a failure into an auditable candidate change, identify the capabilities
most exposed to that change, and decide whether it should become
shared state.

We introduce \system, a failure-driven, regression-gated control loop that
operationalizes these two decisions in three stages: failure observation,
candidate construction, and change admission. For localized repairs, it maps
a mechanism-level failure diagnosis to a typed constraint delta. Prescriptive
constraints specify evidence to retrieve or answer dimensions to cover, while
prohibitive constraints exclude demonstrated confusions, unsupported claims,
and disallowed behaviors. Accumulated evidence can instead trigger a structural
lifecycle proposal. Each proposed change produces an isolated candidate library
version. An independent admission policy then evaluates it on the target,
unseen-family cases (held-out members of the trigger family), historical,
cluster-adjacent, and general replay partitions. Structural proposals
additionally expand replay to every changed or removed routing boundary and
undergo operation-specific checks.
Acceptance commits a new version; rejection retains the current library;
deferral leaves the current library unchanged pending more evidence; and prior
versions are retained for rollback. Cluster adjacency, descriptor similarity,
routing confusion, and observed regressions determine the replay neighborhood,
prioritizing likely collateral effects without testing every skill.

Our evaluation treats a 775-query audit over all 135 skills as a full-library
routing prerequisite and then addresses four questions: overall effectiveness,
constraint design, lifecycle decision and admission, and longitudinal
evolution. It combines a 400-query human-reviewed frozen endpoint, a
time-isolated 20,000-query machine-evaluated audit calibrated against the human
benchmark, matched repair on 120 tasks across 40 high-coverage skills,
lifecycle-action selection on 160 failure families, and matched admission on 60
candidates. Longitudinal evolution is evaluated separately with three seeded
runs over one fixed 160-event stream.

On the human-reviewed frozen benchmark, \system raises answer pass from 82.00\%
to 94.00\%; the calibrated machine audit shows a 4.42-point gain on 19,872
completed Static--\system pairs. Under matched replay, target-only whole-skill
rewriting achieves a 1.95-percentage-point higher target repair rate, but
\system raises overall pass from 88.35\% to 94.05\% and reduces historical
regression from 10.58\% to 5.10\%. Among the constraint variants,
prohibitive-only constraints show better unseen-family generalization than
prescriptive-only constraints, whereas dual-sided constraints maximize target
repair but incur more cross-skill interference than prohibitive-only
constraints. For lifecycle-action selection, the full policy reaches 88.13\%
accuracy. In the separate same-candidate gate study, full replay reaches 95.00\%
decision accuracy and admits none of the 22 candidates adjudicated as unsafe,
at higher validation cost than the no-gate baseline; this finite sample is not
a safety guarantee. On the fixed chronological stream, replay-gated evolution
ends 5.00\% above ungated evolution.

Our contributions are:
\begin{itemize}[leftmargin=*,itemsep=2pt,topsep=2pt]
  \item We formulate persistent skill evolution as a
  \emph{failure-to-change control} problem, separating the evidence that
  triggers a change proposal from the evidence required to admit an instantiated
  candidate into a shared library.
  \item We propose \system, a failure-driven, regression-gated framework that
  constructs isolated candidate versions from typed constraint updates or
  evidence-backed structural proposals, then gates their admission through
  cluster-aware partitioned replay and operation-specific checks.
  \item We provide an industrial evaluation with audited temporal,
  query-level, and semantic-family isolation, separating a full-library
  routing prerequisite from controlled repair, lifecycle-action selection,
  matched admission, and chronological evolution on one fixed stream. The
  results show that library-aware admission improves quality on the evaluated
  stream and reveal how constraint polarity affects unseen-family
  generalization and cross-skill interference.
\end{itemize}

\section{Related Work}

\subsection{Feedback-Driven Agent and Prompt Optimization}

Prompt optimization treats natural-language instructions as an object of
search or iterative revision. APE, OPRO, PromptAgent, ProTeGi, and DSPy
construct, score, or refine instructions from task feedback
\cite{zhou2023ape,yang2024opro,wang2024promptagent,pryzant2023protegi,
khattab2024dspy}; Promptbreeder and TextGrad further cast textual feedback as
an evolutionary or optimization signal \cite{fernando2023promptbreeder,
yuksekgonul2024textgrad}. Self-refinement methods likewise turn critiques,
tool feedback, or verbal reflections into answer or policy revisions
\cite{madaan2023selfrefine,shinn2023reflexion,gou2024critic,zhao2024expel}.

At the agent level, ReAct and Toolformer connect language-model reasoning to
external actions, while SWE-agent, ADAS, and AFlow optimize broader
agent--tool interfaces or workflows \cite{yao2023react,schick2023toolformer,
yang2024sweagent,hu2025adas,zhang2025aflow}. Their feedback loops commonly
score whether a revision solves its triggering task. WebGPT, API-Bank,
ToolLLM, Gorilla, and SWE-bench evaluate browsing or API use
\cite{nakano2021webgpt,li2023apibank,qin2023toolllm,patil2023gorilla,
drouin2024swebench}, and constitutional principles show that textual
constraints can shape behavior \cite{bai2022constitutional}. In contrast,
\system asks whether a versioned change may enter a persistent routed library
after considering historical behavior and routing boundaries.

\subsection{Skill Libraries and Lifecycle Management}

Skill systems distill reusable behavior from trajectories, domain data, or
recurrent workflow experience. They may store instructions, executable
procedures, memory items, or tool-use policies
\cite{wang2026skillx,zheng2025skillweaver,wang2025awm,liu2026hasp}; Voyager
and Generative Agents also illustrate how accumulated behavior or memory can
be reused in continuing agent environments \cite{wang2023voyager,
park2023generative}. In a routed web-QA library, however, a skill also defines
an intent boundary and retrieval behavior. It is therefore not merely a
prompt fragment: changing it can alter both which questions reach the skill
and how the resulting answer is grounded.

Recent work studies skill synthesis, evaluation-guided refinement,
domain-specific evolution, and library maintenance
\cite{ma2026skillgen,gautam2026skillaxe,liu2026skillforge,pu2026skillops,
li2026dynamicskills}. We treat failure-driven rewriting as a baseline and
focus on the admission decision between a candidate and persistent deployment.
The lifecycle controller chooses the operation supported by accumulated
evidence and evaluates its effect outside the triggering failure. This makes
\textsc{create}, \textsc{split}, \textsc{merge}, \textsc{prune},
\textsc{retire}, and \textsc{defer} first-class alternatives to an automatic
rewrite. Our constraint-polarity study is also motivated by evidence that
prohibitive guards can generalize differently from prescriptive directives
\cite{zhang2026guardrails}.
Because a skill's routing, retrieval, constraints, and tests can shadow or
duplicate neighbors, we retain each candidate version, replay manifest, and
admission reason.

\subsection{Retrieval, Routing, and Evaluation for Evolving Agents}

Routing and retrieval determine which skills and evidence a QA agent can act
on. SkillRouter and compositional routing target scalable skill selection,
while work on skill shadowing shows that expanding a library can itself create
competition among otherwise useful skills \cite{zheng2026skillrouter,
gao2026compositional,song2026shadowing}. Adaptive and corrective RAG methods
similarly decide when and how retrieval should be revised in response to query
or evidence quality \cite{asai2024selfrag,jeong2024adaptiverag,yan2024crag,
zhang2024retrievalqa}. They motivate replay against routing-confused and
cluster-adjacent skills, which are plausible recipients of an update's side
effects.

Foundational RAG and dense retrieval work established the value of grounding
generation in retrieved evidence \cite{lewis2020rag,karpukhin2020dpr}; later
methods interleave retrieval with reasoning, select retrieval adaptively, and
survey the resulting design space \cite{trivedi2023interleaving,
jiang2023active,gao2023ragsurvey}. \system instead treats retrieval policy as
a mutable skill component and tests its effects on other routed queries;
context competition further motivates explicit evidence checks
\cite{liu2024lostmiddle}.

Fine-grained RAG evaluation separates retrieved evidence from final answer
quality \cite{es2024ragas,ru2024ragchecker}. Agent benchmarks such as
AgentBench and WebArena provide broad task snapshots
\cite{liu2024agentbench,zhou2024webarena}, while recent skill-evaluation and
benchmark analyses emphasize the need for reproducibility, leakage controls,
and richer evaluation axes \cite{ding2026agentskill,kapoor2024agents}. Our
protocol adds matched changes, a time-ordered stream, human-reviewed frozen
endpoints, and a calibrated machine audit.

\section{Problem Formulation}

\paragraph{Running setting and terminology.}
We study a web-support assistant used for cloud-product questions. A \emph{query}
is one natural-language support request submitted by a user, often a short
question, an error message, or both (for example, a question about an image-pull
permission error or an unexpected bill). Queries are recorded with an event
time and are de-identified before analysis. Historical queries are normalized
and grouped into recurring product--intent clusters. A \emph{skill} is the
reusable operating specification built for one such cluster: it says when the
skill should be selected, where to look for evidence, what an answer should
cover, and which demonstrated confusions it should avoid. It is therefore more
than a canned answer. The same skill is reused by many later queries, and a
change to it becomes shared state for the library.

For a new query, the assistant first routes it to a skill, retrieves current
official evidence, and generates a grounded response. We call the retrieved
pages, passages, and metadata supplied to the generator its \emph{evidence
context}. A \emph{failure} is an answerable query for which this execution
does not meet the evaluation contract: it may have been routed to the wrong
skill, lack needed evidence, state an unsupported fact, omit a required answer
dimension, or present an unusable response. A justified abstention on an
unanswerable query is not treated as a failure. The harness stores the query,
route, evidence context, answer, quality signals, and diagnosis as a failure
trace. The rest of this section formalizes how such traces can propose, but do
not automatically deploy, a library change.

\subsection{Web QA Skill Library and Execution Contract}

Let a historical query corpus be grouped into recurring intent clusters
$\mathcal{K}=\{K_1,\ldots,K_m\}$. For each selected cluster $K_i$, the system
constructs a specialized web QA skill $S_i$ whose routing descriptor summarizes
the cluster intent and representative queries. The resulting library is
$\mathcal{L}=\{S_1,\ldots,S_m\}$. We represent skill $S_i$ as
\begin{equation}
  S_i=(d_i,\pi_i,C_i^{+},C_i^{-},M_i),
  \label{eq:skill}
\end{equation}
where $d_i$ is a routing descriptor, $\pi_i$ is the shared execution
methodology, $C_i^{+}$ and $C_i^{-}$ are prescriptive and prohibitive
constraint memories, and $M_i$ stores source-traceable test experiences.
$C_i^{+}$ specifies official-document targets, web and document-search
keywords, conditional follow-up retrieval, answer dimensions, and recommended
formats. $C_i^{-}$ specifies product or concept confusions, unsupported facts,
URLs, paths, and answering behaviors that must be avoided. Unlike fixed factual
answers, these constraints describe how to obtain and compose an answer from
current evidence.

Given query $x$, a router selects $\hat{i}=r(x,\mathcal{L})$. The selected
skill controls retrieval $E=\rho(x,\pi_{\hat{i}},C_{\hat{i}}^{+})$ and
generation $y=f(x,E,\pi_{\hat{i}},C_{\hat{i}}^{+},C_{\hat{i}}^{-})$.
Here $E$ is the evidence context described above, rather than the model's
unobserved internal context. An evaluator returns answer quality $q(x,y,E)$,
routing correctness when a gold skill is available, cost $c$, and a failure
explanation when the answer does not pass.

\subsection{Failure-Driven Change Decisions}

Failures arrive as a time-ordered stream
$\mathcal{B}=\{b_t\}_{t=1}^{T}$. Each $b_t$ contains a query, observed answer,
retrieved evidence and, when available, a verified reference or human
assessment. At time $t$, a proposal policy chooses
\begin{equation}
  a_t\in\{\textsc{update},\textsc{create},\textsc{split},\textsc{merge},
  \textsc{prune},\textsc{retire},\textsc{defer}\},
  \label{eq:lifecycle-action}
\end{equation}
which transforms the versioned library $\mathcal{L}_t$ into an isolated
candidate $\widetilde{\mathcal{L}}_{t+1}$. \textsc{Update} changes an
attributed component of an existing skill; \textsc{create} covers a stable
uncovered family; \textsc{split} separates a persistently multimodal skill;
\textsc{merge} consolidates redundant boundaries; \textsc{prune} removes
subsumed constraints or examples; \textsc{retire} disables a redundant or
harmful skill while preserving recoverable history; and \textsc{defer}
collects more evidence. Structural operations require repeated evidence rather
than a single low-confidence failure.

The method separates proposing a change from deciding whether to admit it:
\begin{align}
  a_t &= \Pi_{\mathrm{prop}}(b_t,\mathcal{H}_t,\mathcal{L}_t),\\
  g_t &= \Pi_{\mathrm{admit}}(
    \widetilde{\mathcal{L}}_{t+1};
    V^{\mathrm{target}},V^{\mathrm{unseen}},V^{\mathrm{history}},
    V^{\mathrm{adjacent}},V^{\mathrm{general}}),
  \label{eq:proposal-admission}
\end{align}
where $\mathcal{H}_t$ is accumulated failure and library-health evidence,
$a_t$ is the proposed operation, and $g_t\in\{\textsc{accept},
\textsc{reject},\textsc{defer}\}$ is the admission decision. The proposal
policy may be model-assisted; admission is grounded in held-out behavior over
the target, unseen-family, historical, cluster-adjacent, and general replay
sets. Thus, a repair proposed from one failure is not self-certified by only
re-evaluating that triggering query.

A naive updater freely rewrites $S_i$ whenever $b_t$ fails. We
first decide whether the failure is attributable to an existing skill or
indicates a persistent library-structure defect. For the high-frequency update
path, we induce a constraint delta
$\Delta C_t=(\Delta C_t^{+},\Delta C_t^{-})$ from the evaluator evidence and
apply only that typed patch. We seek a patch that improves the target failure
while controlling four side effects: regression on historical successes,
interference with cluster-adjacent skills, constraint redundancy or
contradiction, and increased retrieval or inference cost.

For candidate $\widetilde{S}_i$, define:
\begin{align}
  \Delta Q_{\text{target}} &=
    Q(\widetilde{S}_i;V_i^{\text{target}})
    -Q(S_i;V_i^{\text{target}}),\\
  R_{\text{history}} &=
    \Pr_{x\in V_i^{\text{history}}}
    [q_{\widetilde{S}_i}(x)<q_{S_i}(x)],\\
  I_{\text{adjacent}} &=
    \Pr_{x\in V_i^{\text{adjacent}}}
    [q_{\widetilde{\mathcal{L}}}(x)<q_{\mathcal{L}}(x)].
\end{align}
For the update path evaluated in this paper, our objective is
\begin{equation}
  J(\widetilde{S}_i)=
  \Delta Q_{\text{target}}
  -\lambda R_{\text{history}}
  -\mu I_{\text{adjacent}}
  -\eta\Delta C_{\text{cost}}
  -\xi\Omega(\widetilde{C}_i),
  \label{eq:objective}
\end{equation}
where $\Omega$ penalizes redundant or contradictory constraints and unbounded
skill growth.

\section{\system Failure-to-Change Framework}

\begin{figure*}[t]
  \centering
  \includegraphics[width=\textwidth]{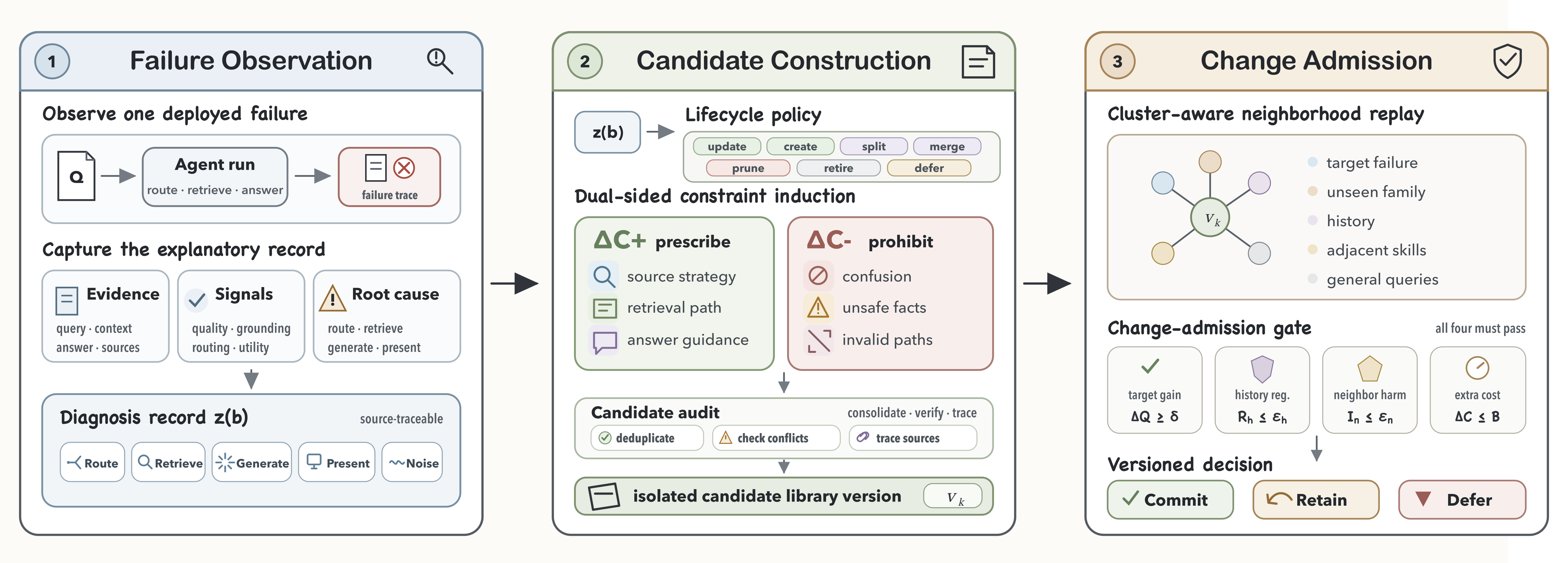}
  \caption{Three aligned stages of \system. \textbf{Failure Observation}
  records an online failure trace and attributes its mechanism.
  \textbf{Candidate Construction} produces an auditable isolated library
  version. \textbf{Change Admission} replays target, unseen-family, history,
  cluster-adjacent, and general cases before committing, retaining, or deferring
  the proposed change. Structural proposals additionally require coverage
  checks.}
  \label{fig:overview}
\end{figure*}

Figure~\ref{fig:overview} illustrates our proposed
three-stage control flow: \textit{Failure Observation}, \textit{Candidate Construction}, and
\textit{Change Admission}. Section~4.1 captures an online failure and attributes its
mechanism. Section~4.2 converts that evidence into an isolated candidate.
Section~4.3 tests the candidate with neighborhood replay before it can enter
the shared library.

The stage boundaries are an explicit control contract. \emph{Failure Observation} records what happened during one live
answer and emits a source-traceable diagnosis record $z(b)$ rather than an
informal bad-case note. \emph{Candidate Construction} turns that record into an
immutable proposed library version and audit record without touching
production. \emph{Change Admission} consumes the candidate plus held-out
replay evidence and returns one versioned decision: commit, retain, or defer.
Thus a failure can create work for the library without directly mutating its
live state.

\subsection{Failure Observation}

For each live query, the harness records the selected skill, retrieved evidence
context, answer, evaluator dimensions, root causes, and concrete issues. This
record distinguishes a wrong answer caused by missing evidence from one caused
by a wrong route or an unsupported generation. It maps a failed run to a
mechanism-level diagnosis
\begin{equation}
z(b)\in\{\textsc{route},\textsc{retrieve},\textsc{generate},
\textsc{present},\textsc{noise}\}.
\end{equation}
\textsc{Route} covers false-positive and false-negative skill selection and
product-intent confusion. \textsc{Retrieve} covers missing or outdated evidence,
invalid URLs, and insufficient source coverage. \textsc{Generate} covers
incorrect conclusions despite available evidence and ungrounded fact
composition. \textsc{Present} covers language mismatch, internal-reasoning
leakage, and redundant or indirect answers. \textsc{Noise} indicates that the
query was incorrectly assigned to the skill's experience memory.

\subsection{Candidate Construction}

The observation-stage diagnosis is not itself the repair. It identifies which
behavioral obligation was absent or which unsafe behavior was insufficiently
prohibited.
Low-confidence cases are assigned to human review or conservatively considered
under multiple diagnoses. We evaluate diagnosis independently against
double-annotated failures rather than assuming the updater's own explanation is
correct.

The diagnosis feeds a two-timescale lifecycle policy. A localized
\textsc{retrieve}, \textsc{generate}, or \textsc{present} defect normally
selects \textsc{update}. Repeated coherent queries that route to the general
fallback select \textsc{create}; persistent multimodality or bidirectional
confusion can select \textsc{split} or \textsc{merge}. Subsumed constraints
select \textsc{prune}, while a skill with no unique validated coverage and
sustained redundancy can be proposed for \textsc{retire}. Ambiguous or
low-support evidence selects \textsc{defer}. Except for local updates,
operations require evidence accumulated across multiple families or
checkpoints.

\paragraph{Dual-Sided Constraint Induction.}

Given diagnosis $z$ and evaluator evidence $e_b$, \system induces a constraint
delta rather than a free-form rewrite:
\begin{equation}
\Delta C_b^{(k)}=
(\Delta C_b^{+},\Delta C_b^{-})=U_z(S_i,b,e_b),
\quad k=1,\ldots,K.
\end{equation}
Prescriptive constraints are written into seven typed sections: three parallel
search strategies (official target pages, web-search keywords, and
document-search keywords), supplemental retrieval paths, answer-dimension
hints, and recommended presentation. Prohibitive constraints are primarily
confusion guards: they state which products, regions, identifiers, billing
concepts, or operational paths must not be conflated. They also prohibit
hard-coding unverified prices, model versions, API fields, control-panel paths,
or URLs as answers. Thus the skill learns a reusable procedure for obtaining
the answer, rather than memorizing the failed case's answer.

We treat the two polarities asymmetrically. Prescriptive items are
evidence-seeking hints rather than a required answer template; prohibitive
items act as explicit behavioral guards against demonstrated failure modes.
This design aims to preserve the model's solution space while excluding unsafe
or repeatedly incorrect regions of behavior. It is a constraint signal, not a
reinforcement-learning reward: no model weights or reward function are updated.

\paragraph{Candidate Consolidation and Structural Proposals.}

Repeated failures can generate duplicate, overly specific, or contradictory
constraints. Before replay, \system merges semantically equivalent items,
rejects case-specific facts, flags conflicts between $C_i^{+}$ and $C_i^{-}$,
and enforces per-section size budgets. Each retained item preserves its source
failure and evaluator evidence for audit.

Structural proposals are consolidated over semantic families rather than
individual queries. Equivalent create proposals are merged; split and merge
proposals must identify the affected routing boundary; prune and retire
proposals must demonstrate that the removed material has no unique validated
coverage. The controller preserves source failures, supporting families,
candidate versions, and decision reasons for audit and rollback.

\subsection{Change Admission}

\paragraph{Cluster-Aware Neighborhood Selection.}
To select cross-skill replay cases, we maintain an interference graph
$G=(V,E)$. Its initial candidate edges connect skills induced from semantically
adjacent query clusters; production routing confusion and observed update
regressions subsequently refine those relationships. For skills $S_i$ and
$S_j$, the edge weight is
\begin{equation}
w_{ij}=\alpha C_{ij}+\beta\,\mathrm{sim}(d_i,d_j)+
\gamma R_{i\rightarrow j},
\label{eq:edge}
\end{equation}
where $C_{ij}$ is empirical bidirectional routing confusion,
$\mathrm{sim}(d_i,d_j)$ is descriptor or memory similarity, and
$R_{i\rightarrow j}$ is the historical frequency with which an update to
$S_i$ regressed examples assigned to $S_j$. The top-$h$ weighted neighbors form
$N_h(i)$. This graph makes validation local: an update need not retest every
skill, but it must test those most likely to be affected.

\paragraph{Partitioned Replay and Change-Admission Gate.}

The harness applies each consolidated constraint delta to an isolated skill
version and constructs
\begin{equation}
V_i=V_i^{\text{target}}\cup V_i^{\text{unseen}}\cup
V_i^{\text{history}}\cup
\bigcup_{j\in N_h(i)}V_j^{\text{adjacent}}\cup V^{\text{general}}.
\end{equation}
The target set contains the triggering failure; the unseen set contains
semantic-family members excluded from proposal construction. The historical
set contains previously successful examples for $S_i$. Cluster-adjacent sets
contain positive examples for confused skills and boundary negatives for
$S_i$. The general set detects over-broad specialized routing.

Candidate $k$ is feasible only if
\begin{align}
\Delta Q_{\text{target}}^{(k)}&\ge\delta, &
R_{\text{history}}^{(k)}&\le\epsilon_h,\\
I_{\text{neighbor}}^{(k)}&\le\epsilon_n, &
\Delta C_{\text{cost}}^{(k)}&\le B.
\end{align}
Among feasible candidates, the system selects the one maximizing
Eq.~\ref{eq:objective}. If no candidate is feasible, the original skill is
retained and the failure is queued for human review or a library-level
split/merge operation. Accepted changes are committed atomically with the
previous version, validation records, and affected-neighbor set retained for
audit and rollback.

\paragraph{Structural Changes and Lifecycle Monitoring.}

For a structural proposal, replay expands from one skill to every changed or
removed routing boundary. A create operation must improve uncovered-family
coverage without absorbing general or neighboring queries. Split and merge
operations must improve boundary quality while retaining the union of
historical successes. Prune and retire operations must preserve all unique
validated behavior and remain reversible. The gate therefore evaluates a
candidate library version, not only the triggering answer.

Constraint accumulation and library structure are monitored across
checkpoints. Repeatedly unused, subsumed, or conflicting items become prune
candidates, while recurring uncovered query families trigger create proposals.
Persistent multimodality, duplicate coverage, or routing confusion can trigger
split, merge, or retire proposals. Every accepted operation records its trigger,
supporting families, affected skills, replay manifest, decision, and previous
version. This provides a complete lifecycle chain from online failure through
diagnosis, proposal, validation, commit, monitoring, and rollback.

\section{Experimental Setup}

We organize the evaluation around four questions that follow the intended
deployment path from end-to-end quality to persistent library maintenance:
\begin{description}[leftmargin=0pt,labelindent=0pt,itemsep=2pt,topsep=2pt]
  \item[RQ1.] \emph{Overall effectiveness:} Does \system improve independent
  answer quality over static and ungated alternatives?
  \item[RQ2.] \emph{Constraint design:} How do prescriptive, prohibitive, and
  dual-sided constraints trade off repair, unseen-family generalization,
  overconstraint, and cross-skill interference?
  \item[RQ3.] \emph{Lifecycle decision and admission:} Can library evidence
  select the appropriate lifecycle operation and prevent collateral damage
  when admitting a candidate?
  \item[RQ4.] \emph{Longitudinal evolution:} Under time-ordered failures, can
  gated lifecycle management accumulate gains without late-stage regression?
\end{description}

\subsection{Datasets}

Our in-domain source is a historical query-clustering snapshot from \provider:
925,507 cluster records, 1,275,341 query occurrences, and 135 specialized
skills derived from historical query clusters. Each skill has 15 representative
queries (2,025 rows; 2,023 unique normalized queries). We retain 40
high-coverage skills spanning 15 product or intent groups for controlled
experiments. A balanced 400-query development manifest supports calibration
and routing-boundary analysis only; it predates the build and is never used as
a post-deployment endpoint.

For independent evaluation, we export a timestamped slice from a later
post-build production window. After scope, deduplication, routing-similarity,
and privacy filters, 55,828 queries remain eligible. We sample 10 queries per
controlled skill, yielding 400 post-build queries with zero exact normalized
overlap with construction, update, or development data. The answer-quality
layer comprises 241 adjudicated semantic families with no family overlap with
construction, evolution, or gate validation. Candidate routes organize
annotation only; final labels are independently cross-checked. The annotation
workbook records answerability, minimal answer points, official evidence, and
a primary failure category separately from the routing label.

\begin{table}[H]
  \caption{Core industrial data assets. Frozen-test skills report
  candidate-routing strata/final Gold labels.}
  \label{tab:data}
  \centering
  \scriptsize
  \begin{tabular}{lrrl}
    \toprule
    Asset / split & Queries & Skills & Status\\
    \midrule
    Source clustering snapshot & 1,275,341 & 135 & verified\\
    Post-build routing audit & 400 & 40 & human-validated routes\\
    Full-library routing audit & 775 & 135 & 675 specialized + 100 general\\
    Frozen answer test & 400 & 40/39 & 241 semantic families\\
    Polarity repair tasks & 120 & 40 & three families per skill\\
    Matched replay baseline & 10,080 & 40 & 120 tasks; three seeds\\
    Matched gate candidates & 60 & 135 & safety Gold + paired rules\\
    Evolution outputs & 12,000 & 135$\rightarrow$151 &
      160 events; three seeds\\
    Post-build machine audit & 20,000 & -- & time-isolated; calibrated judge\\
    \bottomrule
  \end{tabular}
\end{table}

\subsection{Evaluation Protocol}

\paragraph{Constraint-polarity study.}
We evaluate constraint polarity independently of a long-horizon deployment
sequence. Starting from the same initialized versions of 40 skills,
experimenters select three failure families per skill, yielding 120 repair
tasks. Each task is evaluated under four conditions: no update
(\emph{Static}), positive-only constraints, negative-only constraints, and
dual-sided constraints. Every condition uses seeds 1--3 and the same 14-item
replay manifest: one target failure, three unseen queries from the same family,
five previously successful queries, and five queries assigned to a
cluster-related neighboring skill. This produces 1,440 runs and 20,160
scheduled query-level replay outputs.

All conditions use \texttt{Qwen-Plus}, frozen skill-specific retrieval, at
most six search calls, a 12,000-token budget, and the blinded evaluator. Six
runs fail before review (timeouts or upstream errors), leaving 20,076
evaluable outputs; an intention-to-treat check counts missing outputs as
failures. Retrieval depth, retrieval-ordering thresholds, and all skill-specific
retrieval settings are fixed within each paired comparison and retained in the
run manifest.

\paragraph{RQ3: lifecycle decision and admission.}
For operation selection, we compare a rule-only policy,
an LLM that sees only the current failure, an LLM with skill history, and the
full lifecycle policy with coverage, conflict, redundancy, and regression
evidence. The paired gate study applies no gate, history-only gate, and full
lifecycle replay to the same 60 concrete candidate changes. Across conditions,
we freeze the proposed operation, candidate version, target output, replay
queries, model outputs, and thresholds; only the evidence available to the
admission rule changes. For each decision, we retain the previous version,
candidate diff, partition-level replay outcomes, decision reason, and
commit-or-retain result. Threshold sensitivity varies only $\tau$ on these
same full-replay records; the matched-policy comparison uses the frozen default
$\tau=0.20$. This prevents an easier candidate set or a different generation
from being credited to the gate.

\paragraph{RQ2: target-only rewriting control.}
We additionally compare \system with a strong deployment-style baseline that
rewrites the whole selected skill and validates only the triggering target.
Both methods use the same 120 failure tasks, three seeds, and 14-partition
replay manifest, yielding 5,040 outputs per method.

\paragraph{RQ4: chronological evolution.}
The chronological study compares Static, Update-only, Lifecycle without gate,
Lifecycle with history-only gate, and full \system over the same ordered
failure stream.

\paragraph{Metrics.}

We report routing top-1 accuracy, Macro-F1, top-3 recall, and general-query
absorption; evidence recall,
official-source coverage, and retrieval cost; and answer correctness,
completeness, groundedness, citation correctness, hallucination,
overconstraint, and overall pass. Repair analysis reports target repair rate
(TRR), historical regression rate (HRR), neighbor interference rate (NIR),
candidate acceptance, and validation cost. Lifecycle analysis additionally
reports operation-selection accuracy/Macro-F1, coverage and routing conflict,
library churn, rollback frequency, and cost per accepted operation.

\paragraph{Annotation and statistical testing.}

The annotation workbook separates routing, answerability, answer-key,
evidence, and failure labels. The answer-quality layer labels minimal answer
points, official evidence, and primary failure types. On 200 double-annotated
queries, $\kappa$ is 0.873 for answerability, 0.894 for evidence sufficiency,
and 0.965 for semantic-family identity; on 1,000 corresponding outputs it is
0.876--0.971 across quality labels. The remaining outputs receive one final
human review after rubric calibration. The LLM evaluator is calibrated only
for secondary scaling analyses and does not replace human Gold.

For lifecycle operations, two annotators label 160 failure families with one
of seven actions. The first 120 receive independent labels with 94.17\% raw
agreement ($\kappa=0.928$); the remaining 40 receive a second-label pass with
90.00\% agreement ($\kappa=0.876$); disagreements are adjudicated. Gate labels
are independently checked on all 60 candidates (96.67\% agreement;
$\kappa=0.927$). Gate strategies use the same candidate, replay outputs, and
thresholds, changing only the admission rule. Chronological evaluation sorts
160 failures by event time, repeats three generation seeds, and reruns the
same 400 frozen queries at $L0$, $L40$, $L80$, $L120$, and $L160$.

For the polarity study, paired comparisons align outputs by task, seed, and
replay item. We compute 95\% confidence intervals by resampling the 120 tasks
with replacement and use the exact McNemar test for paired binary outcomes.
Because the study compares several correlated outcomes, we report the
intervals as mechanism-focused evidence and avoid interpreting an isolated
uncorrected \(p\)-value as a universal advantage.

All answer-generation runs use \texttt{Qwen-Plus}. Paired conditions share
the generator, retrieval backend, retrieval ordering configuration, depth, and budget; the
run manifest retains prompts, retrieval settings, thresholds, seed, and
candidate-library version. The frozen endpoint assigns one recorded output per
method--query pair, balancing seeds 1--3 across queries rather than repeating
every pair three times. We report calls, tokens, and latency as portable cost
proxies.

For the independent large-scale post-build audit, we freeze a 20,000-query
manifest drawn after the library build and exclude query and semantic-family
overlap with construction, evolution, and gate-validation data. The manifest
contains 4,800 semantic families and is stratified as 6,000 head, 6,000
mid-frequency, 5,000 tail, and 3,000 general queries. Static, ungated
lifecycle, and full \system use the same router, generator, retrieval snapshot,
and maximum six-call budget. A separately frozen machine judge is calibrated on
the 400-query human Gold benchmark (94.50\% agreement, $\kappa=0.847$, and
0.964 pass F1); we therefore describe this audit as \emph{machine-evaluated},
rather than as a substitute for human quality assessment.

\paragraph{Evidence hierarchy.}
The 400-query endpoint supplies human Gold; the calibrated 20,000-query audit
tests a larger time-isolated population; same-candidate comparison isolates
the admission rule; and repeated checkpoints test one failure stream. Machine
judgment does not replace human Gold, nor do three seeds constitute independent
deployments.

\section{Results and Analysis}

\paragraph{Routing prerequisite.}
The 775-query full-library routing audit is an operational prerequisite rather
than an effectiveness endpoint. Across all 135 skills, it obtains 90.45\%
top-1 accuracy, 89.51\% Macro-F1, and 97.03\% top-3 recall; tail-skill top-3
recall is 95.11\%, while 96.00\% of general queries are handled as
non-specialized. Thus, cluster-adjacent candidates remain retrievable for the
replay protocol.

\subsection{RQ1: Overall Effectiveness}

The isolated post-build benchmark contains 400 queries, 241 semantic families,
and 2,000 method outputs. Two annotators independently review 1,000 outputs
and adjudicate 31 disagreements; the remaining 1,000 receive one final human
review. The LLM judge agrees with final human overall pass on 96.9\%
($\kappa=0.850$), supporting its use for the separately reported machine
audit but not replacing human Gold.

\paragraph{Human-reviewed frozen endpoint.}
\label{sec:human-frozen}

Table~\ref{tab:main} answers RQ1 on the 400-query frozen benchmark. Static
skills pass 82.00\% of queries, while \system passes 94.00\%, an absolute gain
of 12.00 points (paired query-bootstrap 95\% CI: [8.75, 15.50]). The paired
outcomes contain 50 repaired failures and two regressions
(exact McNemar \(p<10^{-12}\)). Correctness improves from 94.00\% to 98.75\%,
and hallucination falls from 5.00\% to 1.75\%; the improvement is therefore not
obtained by increasing refusal, whose measured overconstraint rate is zero for
\system.

\begin{table*}[t]
  \caption{Human-reviewed answer quality on the 400-query frozen industrial
  test. Each method contributes one output per query. Best values are bold.}
  \label{tab:main}
  \centering
  \scriptsize
  \begin{tabular}{lrrrrrrr}
    \toprule
    Method & Correct.$\uparrow$ & Complete.$\uparrow$ & Grounded$\uparrow$ &
    Citation$\uparrow$ & Pass$\uparrow$ & Halluc.$\downarrow$ &
    OverC.$\downarrow$\\
    \midrule
    Static Skills & 94.00 & 91.50 & 94.00 & 92.25 & 82.00 & 5.00 & 1.00\\
    Positive only & 96.00 & 92.50 & 94.75 & 93.75 & 86.75 & 3.75 & 3.00\\
    Negative only & 96.75 & 95.50 & 95.50 & 95.50 & 89.50 & 3.50 & 0.25\\
    Dual sided & 97.50 & 96.50 & 96.25 & 97.75 & 91.75 & 2.00 & 0.50\\
    \system & \textbf{98.75} & \textbf{97.00} & \textbf{96.75} &
    \textbf{98.50} & \textbf{94.00} & \textbf{1.75} & \textbf{0.00}\\
    \bottomrule
  \end{tabular}
\end{table*}

The frozen test reproduces the constraint-polarity ordering observed in the
larger replay study. Negative-only constraints exceed positive-only constraints
by 2.75 pass-rate points (CI: [1.00, 4.75]), with 13 repaired queries and two
regressions. Adding both polarities raises pass to 91.75\%, and the complete
\system adds a further 2.25 points over dual-sided constraints
(CI: [0.50, 4.00]; 11 repairs and two regressions). The stronger endpoint
performance is accompanied by lower hallucination rather than additional
refusal.

The gain is also positive in each adequately sized language group (Chinese,
mixed Chinese--English, and English). Because sampling is balanced by candidate
skill rather than traffic frequency, these subgroup results measure audit-set
coverage, not production-weighted fairness.

\paragraph{Large-scale post-build confirmation.}

The large-scale post-build audit tests whether the quality effect extends beyond
the controlled 40-skill repair subset. On 19,872 completed Static--Full pairs,
full \system raises machine-evaluated pass from 85.80\% to 90.22\% (+4.42
points; semantic-family clustered-bootstrap 95\% CI: [4.07, 4.76]), with 1,069
improvements and 190 regressions (exact McNemar $p<10^{-12}$). Groundedness and
citation correctness increase by 1.23 and 1.32 points, while hallucination and
overconstraint decrease by 1.01 and 0.27 points. The largest pass improvement
appears on tail queries (+6.74 points); it remains positive for head (+3.61),
mid-frequency (+4.13), and general (+2.74) queries. Full \system also exceeds
ungated lifecycle by 2.97 points on 19,855 completed pairs. This is a
time-isolated, calibrated machine audit rather than a production-traffic
estimate. Full \system uses 5.20 retrieval calls and 2.71 seconds per query,
versus 3.15 calls and 1.75 seconds for Static Skills.

\begin{table}[t]
  \caption{20K post-build, machine-evaluated audit. The Static--Full comparison
  contains 19,872 completed pairs; rates are percentages and calls are per
  completed query.}
  \label{tab:machine-audit}
  \centering
  \scriptsize
  \setlength{\tabcolsep}{2.4pt}
  \begin{tabular}{lrrrrrr}
    \toprule
    Method & Pass$\uparrow$ & Ground.$\uparrow$ & Cite.$\uparrow$ &
    Halluc.$\downarrow$ & OverC.$\downarrow$ & Calls$\downarrow$\\
    \midrule
    Static & 85.80 & 96.52 & 95.84 & 3.22 & 1.28 & \textbf{3.15}\\
    No gate & 87.26 & 96.45 & 96.12 & 3.46 & 1.79 & 4.10\\
    Full \system & \textbf{90.22} & \textbf{97.75} & \textbf{97.17} &
      \textbf{2.21} & \textbf{1.01} & 5.20\\
    \bottomrule
  \end{tabular}
\end{table}

\begin{figure*}[t]
  \centering
  \includegraphics[width=.96\textwidth,height=.270\textwidth]{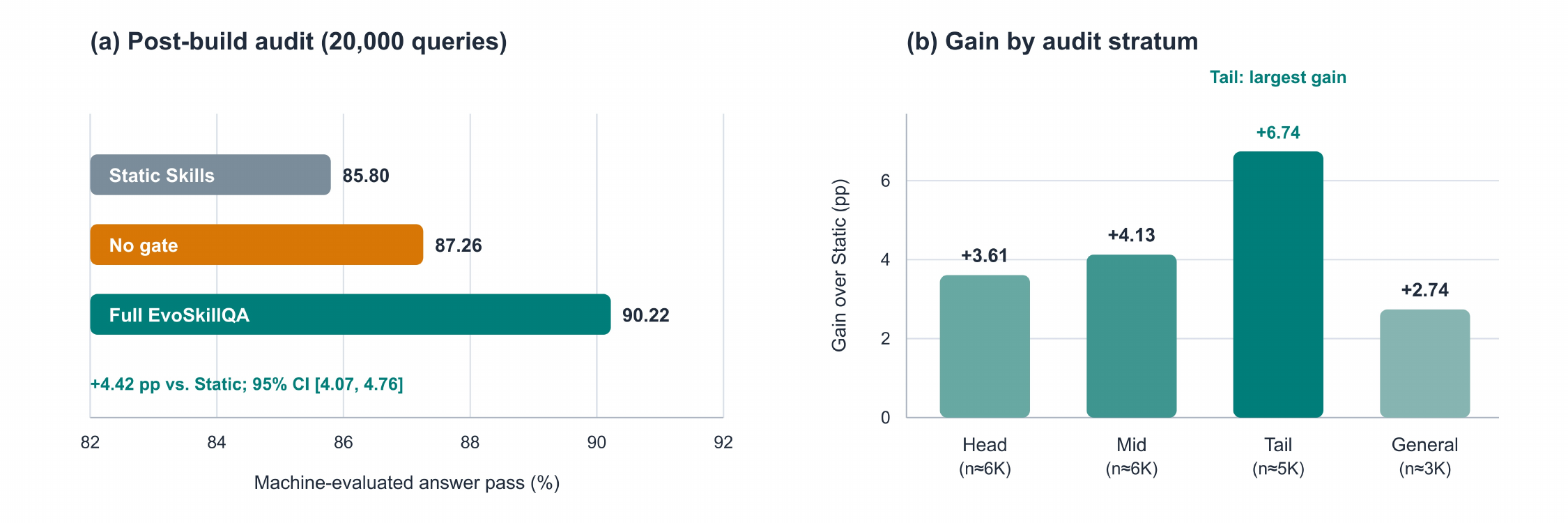}
  \caption{Time-isolated post-build machine audit (20,000 queries; 19,872
  completed Static--Full pairs). (a) \system improves answer pass over Static
  and ungated lifecycle. (b) The gain is positive in every pre-registered
  stratum and largest on tail queries.}
  \label{fig:machine-audit}
\end{figure*}

\paragraph{Answer to RQ1.}
\system improves answer quality in both the human-reviewed frozen endpoint and
the larger time-isolated machine audit. The two evaluations support a quality
gain beyond the controlled repair subset while preserving the distinction
between human Gold and calibrated machine evidence.

\subsection{RQ2: Constraint Repair--Interference Trade-off}

Table~\ref{tab:strong-baseline} tests whether the improvement follows merely
from rewriting a failed skill. Whole-skill rewriting with target-only
validation repairs 96.67\% of trigger queries, 1.95 points more than \system.
That local advantage reverses once the update is evaluated as shared state:
\system improves unseen-family, historical, and cluster-adjacent pass by 3.06,
5.78, and 8.72 points, respectively. Overall pass rises from 88.35\% to
94.05\%, while historical regression falls from 10.58\% to 5.10\% and
hallucination from 4.03\% to 1.33\%. The paired three-seed gain is 5.69 points
(95\% \(t\)-interval: [3.47, 7.91]) and is positive in every seed. This
protection costs additional retrieval: mean search calls rise from 3.07 to 5.50.

\begin{table*}[t]
  \caption{Target-only whole-skill rewriting baseline on the same 120 failures,
  three seeds, and 14-item manifests (5,040 outputs per method). Rates are
  percentages.}
  \label{tab:strong-baseline}
  \centering
  \scriptsize
  \begin{tabular}{lrrrrrrrr}
    \toprule
    Method & Target$\uparrow$ & Unseen$\uparrow$ & History$\uparrow$ &
    Adjacent$\uparrow$ & Overall$\uparrow$ & Regression$\downarrow$ &
    Halluc.$\downarrow$ & Calls$\downarrow$\\
    \midrule
    Whole-skill rewrite + target-only & \textbf{96.67} & 89.63 & 89.00 &
      85.28 & 88.35 & 10.58 & 4.03 & \textbf{3.07}\\
    \system (full replay) & 94.72 & \textbf{92.69} & \textbf{94.78} &
      \textbf{94.00} & \textbf{94.05} & \textbf{5.10} & \textbf{1.33} & 5.50\\
    \bottomrule
  \end{tabular}
\end{table*}

Negative-only reaches 95.70\% overall replay pass, 1.10 points above
positive-only (95\% CI: [0.16, 2.02]); it improves unseen-family pass by 2.89
points and reduces neighbor interference by 1.51 points. Dual-sided constraints
repair the most targets (95.26\%) but raise interference by 2.12 points.

\paragraph{Answer to RQ2.}
Prohibitive constraints provide the strongest repair--generalization balance in
this study. Dual-sided constraints maximize immediate target repair, whereas
target-only whole-skill rewriting underestimates shared-library harm.

\subsection{RQ3: Lifecycle Decision and Safe Admission}

\paragraph{RQ3a: choosing the lifecycle operation.}

On 160 labeled failure families, rule-only selection reaches 58.75\% accuracy
and 52.23 Macro-F1.
Giving an LLM only the current failure raises these scores to 73.75\% and
68.47. Adding the current skill and its historical cases reaches 85.63\% and
82.43. The full policy, which also observes uncovered-family evidence,
cross-skill routing conflict, redundancy, unique coverage, and replay risk,
achieves 88.13\% accuracy and 86.14 Macro-F1. The gain in Macro-F1 is
important because update dominates the stream (58/160 Gold actions), whereas
merge, prune, and retire each have only 14 Gold cases. Per-action F1 for the
full policy ranges from 76.19 for defer to 93.81 for update, indicating that
the residual difficulty is deciding when evidence is insufficient rather than
always choosing a structural change.

\begin{figure*}[t]
  \centering
  \includegraphics[width=\textwidth]{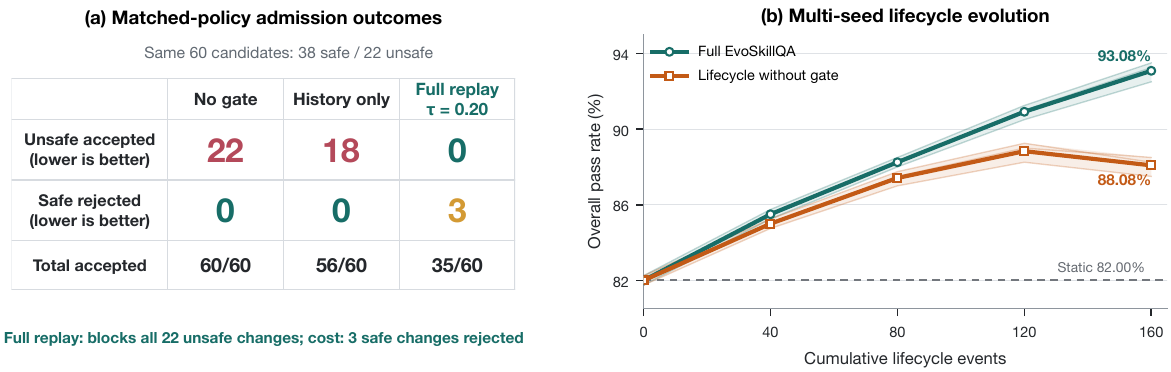}
  \caption{Lifecycle-control evidence. (a) Matched-policy outcomes on the same
  60 adjudicated candidates (38 safe, 22 unsafe). No gate
  and history-only admit 22 and 18 unsafe changes, respectively. At the default
  $\tau=0.20$, full replay admits no unsafe changes and accepts 35/60
  candidates, at the cost of rejecting three safe changes. (b) Mean frozen-test
  quality across three seeded runs; thin lines and shading show individual runs
  and their range, and segments connect checkpoint means only.}
  \label{fig:lifecycle-results}
\end{figure*}

\paragraph{RQ3b: admitting a candidate.}

On the same 60 candidates (38 safe, 22 unsafe),
Figure~\ref{fig:lifecycle-results}(a) compares matched admission policies by
reporting their decision outcomes directly. No gate accepts all 60 candidates,
including all 22 unsafe changes; history-only accepts 56, including 18 unsafe
changes. Full replay at the default $\tau=0.20$ accepts 35 candidates, with
zero unsafe admissions and three safe false rejections, and reaches 95.00\%
decision accuracy. Its 11.00 calls (versus 2.00) are an explicit cost.
The 0/35 observed unsafe rate has an 8.57\% rule-of-three upper bound, not a
safety guarantee.

At Top-10 and $\tau=0.20$, the 40-skill scope misses all seven cross-library
candidates; the 135-skill scope blocks six, with one miss and one false
rejection, at 2.07$\times$ audit-token cost. Top-20 finds all seven but produces
three false rejections at 3.31$\times$ cost.

\paragraph{Answer to RQ3.}
Failure-family and library evidence improve both operation selection and
admission decisions. Full replay trades coverage and cost for substantially
lower observed collateral risk; it is a control mechanism, not a safety proof.

\subsection{RQ4: Longitudinal Lifecycle Evolution}

Across three seeded runs of the same 160-event chronological stream
(Figure~\ref{fig:lifecycle-results}(b)), full \system reaches 93.08\%
frozen pass (95\% \(t\)-interval: [91.79, 94.38]) versus 88.08\%
([86.79, 89.38]) without a gate. The paired improvement is 5.00 points
([4.38, 5.62]) and is positive for all three seeds. Mean checkpoint quality
under full replay increases monotonically from 82.00\% to 85.50\%, 88.25\%,
90.92\%, and 93.08\%. Ungated evolution rises to 88.83\% at L120 and then
falls to 88.08\%.

At L160, full replay also lowers hallucination from 5.67\% to 2.58\% and
routing conflict from 6.50\% to 2.10\%. Mean historical regression falls from
0.92\% to 0.08\%, and cross-skill interference from 0.42\% to zero.
The final library has 151 active skills under full replay versus 159 without a
gate. The three seeds quantify run variance on one fixed stream.

\paragraph{Answer to RQ4.}
On this fixed chronological stream, replay-gated evolution accumulates quality
through all five checkpoints, while ungated evolution improves initially and
then declines. This is longitudinal evidence under one stream, not a claim of
independent multi-deployment replication.

\subsection{Cost and Error Analysis}

Prescriptive feedback can overfit an answer path, while prohibitive feedback
excludes a demonstrated failure region. Negative-only patches generalize best;
dual-sided patches maximize immediate repair at higher interference.

\paragraph{Limitations.}
Primary repair and longitudinal experiments cover 40 high-coverage skills;
the 20,000-query audit is machine-evaluated. We study one domain, 60 matched
candidates, and three seeds on one stream. Zero unsafe acceptances has an
8.57\% rule-of-three upper bound.

\section{Conclusion}

Shared skill libraries must learn from failures without spreading local
regressions. We introduce \system, a failure-driven, regression-gated framework
that builds traceable isolated candidates and admits them only after replay
across target, unseen-family, historical, neighboring, and general behavior.

Across 120 matched failures, \system raises overall replay pass from 88.35\%
to 94.05\% and lowers historical regression from 10.58\% to 5.10\%. Gains are
12.00 points on the 400-query human benchmark and 4.42 on the 20,000-query
machine audit. Full replay achieves 95.00\% admission accuracy on 60 candidates;
chronological evolution ends 5.00 points above no-gate.

Repairing a bad case warrants a proposal, not deployment: production changes
must also pass regression replay beyond the triggering query across
unseen-family, historical, neighboring, and general cases, retain traceable
provenance, and support explicit rollback throughout the versioned lifecycle.

\ifdefined\ARXIVPREPRINT
  \appendix

\section{Extended Experimental Detail}

This appendix preserves the detailed audit and ablation results omitted from
the page-limited conference manuscript. All rates are percentages unless
otherwise noted.

\subsection{Data Assets and Annotation}

\begin{table}[H]
  \caption{Complete industrial data audit. Frozen-test skills report
  candidate-routing strata/final Gold labels.}
  \label{tab:app-data}
  \centering
  \scriptsize
  \setlength{\tabcolsep}{2pt}
  \begin{tabular}{p{0.38\columnwidth}rrp{0.28\columnwidth}}
    \toprule
    Asset / split & Queries & Skills & Status\\
    \midrule
    Source clustering snapshot & 1,275,341 & 135 & verified\\
    Skill example bank & 2,025 & 135 & build-derived\\
    Explicit update log & 604 & -- & exclusion only\\
    Development/calibration & 400 & 40 & verified; non-test\\
    Post-build routing audit & 400 & 40 & human-validated routes\\
    Full-library routing audit & 775 & 135 & stratified + general\\
    Full-library interference probes & 1,674 & 135 & 60 candidates; 667 families\\
    Held-out tail extension & 90 & 18 & outside controlled 40-skill subset\\
    Polarity repair tasks & 120 & 40 & three families per skill\\
    Scheduled replay outputs & 20,160 & 40 & 20,076 evaluable\\
    Strong-baseline outputs & 10,080 & 40 & 120 tasks; three seeds\\
    Lifecycle operation families & 160 & 135 & all double annotated\\
    Matched gate candidates & 60 & 135 & 38 safe; 22 unsafe\\
    Chronological evolution outputs & 12,000 & 135$\rightarrow$151 &
      five checkpoints; three seeds\\
    Frozen answer test & 400 & 40/39 & 241 families; human-reviewed\\
    \bottomrule
  \end{tabular}
\end{table}

\begin{table}[H]
  \caption{Verified routing audits. Historical runs and the post-build audit
  use different query pools and are not an evolution comparison.}
  \label{tab:app-routing}
  \centering
  \small
  \begin{tabular}{lrrrr}
    \toprule
    Audit set & Queries & Top-1 & Macro-F1 & Top-3\\
    \midrule
    Iteration 4 & 408 & 88.00 & 86.90 & --\\
    Iteration 5 & 407 & 88.00 & 86.80 & --\\
    Post-build 40-skill & 400 & 95.25 & 94.39 & --\\
    Full-library 135-skill & 775 & 90.45 & 89.51 & 97.03\\
    \bottomrule
  \end{tabular}
\end{table}

The post-build frozen pool contains 241 adjudicated semantic families and zero
family overlap with construction, evolution, or gate-validation data. Of 400
queries, 200 are independently double annotated. Across the corresponding
1,000 method outputs, human agreement ranges from Cohen's $\kappa=0.876$ for
correctness to 0.971 for overall pass. The calibrated LLM evaluator agrees
with final human overall-pass judgments on 96.9\% of outputs
($\kappa=0.850$); its failure-detection precision, recall, and F1 are 83.3\%,
90.7\%, and 86.9\%.

The interference audit starts from 1,800 generated boundary probes over the
same 60 candidate patches. Quality and leakage screening excludes 126 probes:
64 semantic duplicates, 34 unnatural expressions, 19 ambiguous Gold
boundaries, and nine trigger-family leaks. The retained 1,674 probes cover 667
semantic families and have zero retained construction overlap or family
leakage. Of 300 independently double-annotated probes, annotators agree on 289
(96.33\%, Cohen's $\kappa=0.900$); all 11 disagreements are adjudicated.

\subsection{Strong Baseline, Admission, and Final Lifecycle State}

\begin{table}[H]
  \caption{Strong repair baseline over 5,040 outputs per method.}
  \label{tab:app-strong}
  \centering
  \scriptsize
  \begin{tabular}{lrrrrrr}
    \toprule
    Method & Target & Unseen & History & Adjacent & Overall & HRR\\
    \midrule
    Whole-skill + target-only & \textbf{96.67} & 89.63 & 89.00 & 85.28 &
      88.35 & 10.58\\
    \system + full replay & 94.72 & \textbf{92.69} & \textbf{94.78} &
      \textbf{94.00} & \textbf{94.05} & \textbf{5.10}\\
    \bottomrule
  \end{tabular}
\end{table}

\begin{table}[H]
  \caption{Matched change-admission study on 60 candidate library updates.
  Unsafe accepted is measured against adjudicated safety Gold.}
  \label{tab:app-gate}
  \centering
  \scriptsize
  \setlength{\tabcolsep}{2.1pt}
  \begin{tabular}{lrrrrrr}
    \toprule
    Gate & Accept & Cover. & Acc. & Unsafe &
    Risk & Calls\\
    \midrule
    No gate & 60/60 & \textbf{100.00} & 63.33 & 22 & 36.67 & \textbf{2.00}\\
    History only & 56/60 & 93.33 & 70.00 & 18 & 32.14 & 4.00\\
    Full lifecycle replay & 35/60 & 58.33 & \textbf{95.00} & \textbf{0} &
      \textbf{0.00} & 11.00\\
    \bottomrule
  \end{tabular}
\end{table}

\begin{figure}[H]
  \centering
  \includegraphics[width=.92\columnwidth]{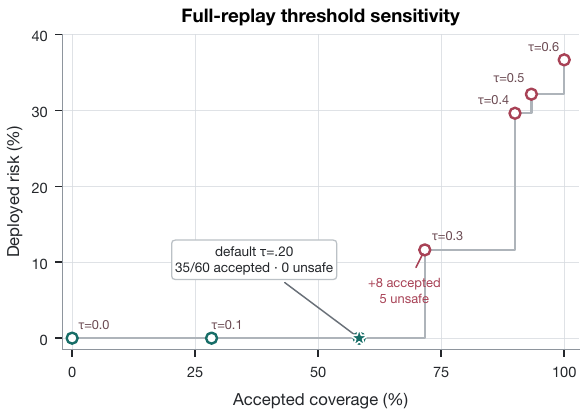}
  \caption{Full-replay threshold sensitivity on the same 60 candidates. Points
  are discrete operating settings, not samples from a continuous response.
  The default $\tau=0.20$ is the last observed zero-risk point; relaxing it to
  0.30 admits eight additional candidates, five of which are unsafe.}
  \label{fig:app-gate-threshold}
\end{figure}

\begin{table}[H]
  \caption{Final state after three seeded executions of 160 chronological
  failure events. Values are seed means; brackets are 95\% \(t\)-intervals.}
  \label{tab:app-lifecycle-final}
  \centering
  \scriptsize
  \begin{tabular}{lrrrrr}
    \toprule
    Method & Final Pass$\uparrow$ & Halluc.$\downarrow$ &
    Conflict$\downarrow$ & HRR$\downarrow$ & NIR$\downarrow$\\
    \midrule
    Lifecycle, no gate & 88.08 [86.79, 89.38] & 5.67 & 6.50 & 0.92 & 0.42\\
    Full \system & \textbf{93.08 [91.79, 94.38]} & \textbf{2.58} &
      \textbf{2.10} & \textbf{0.08} & \textbf{0.00}\\
    \bottomrule
  \end{tabular}
\end{table}

The paired final-pass gain is 5.00 points [4.38, 5.62] and favors \system in
all three seeds. Final skill counts are 159 for ungated lifecycle and 151 for
full \system. Full replay records three false rejections in the 60-candidate
admission study.

\begin{table}[H]
  \caption{Independent annotation agreement in the added studies.}
  \label{tab:app-agreement}
  \centering
  \scriptsize
  \setlength{\tabcolsep}{3pt}
  \begin{tabular}{lrrr}
    \toprule
    Label set & Items & Raw agreement & Cohen's $\kappa$\\
    \midrule
    Full-library routing & 220 & 96.36 & 0.963\\
    Strong-baseline overall pass & 150 & 96.00 & 0.828\\
    Gate safety & 60 & 96.67 & 0.927\\
    Remaining lifecycle operations & 40 & 90.00 & 0.876\\
    \bottomrule
  \end{tabular}
\end{table}

\begin{figure*}[t]
  \centering
  \includegraphics[width=\textwidth]{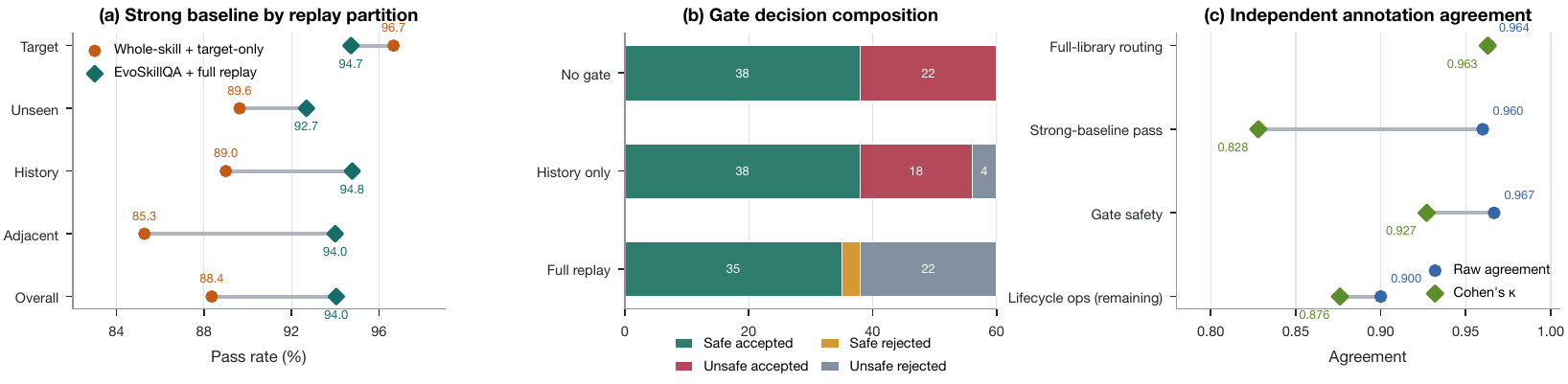}
  \caption{Additional evidence views. (a) Whole-skill rewriting repairs the
  trigger most aggressively, whereas full replay preserves unseen, historical,
  and adjacent partitions. (b) Full replay trades three safe rejections for
  eliminating observed unsafe admissions in the 60-candidate study.
  (c) Independent labels show high raw agreement; Cohen's $\kappa$ additionally
  discounts chance agreement.}
  \label{fig:app-evidence-summary}
\end{figure*}

\subsection{Full-Library Visibility and Tail Extension}

\begin{figure*}[!t]
  \centering
  \includegraphics[width=\textwidth]{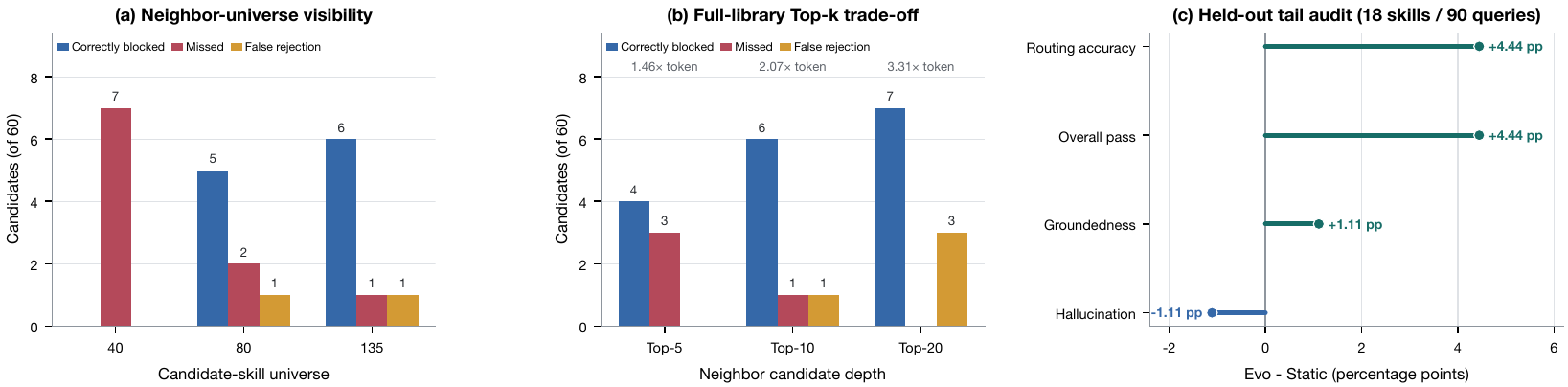}
  \caption{Incremental full-library evidence. (a) Expanding the neighbor
  universe reveals collateral candidates invisible to the 40-skill scope.
  (b) Deeper Top-$k$ retrieval reduces misses but increases false rejection and
  audit cost. (c) On 18 held-out tail skills, evolution improves routing,
  answer pass, and groundedness while reducing hallucination.}
  \label{fig:app-incremental-audit}
\end{figure*}

\begin{table}[H]
  \caption{Neighbor-universe audit on the same 60 candidate patches at
  Top-10 and $\tau=0.20$. NIR and conflict are percentages; token cost is
  relative to the 40-skill audit reference.}
  \label{tab:app-universe}
  \centering
  \scriptsize
  \setlength{\tabcolsep}{2.5pt}
  \begin{tabular}{rrrrrrrr}
    \toprule
    Skills & Blocked & Missed & False rej. & Accept & NIR & Conflict & Token$\times$\\
    \midrule
    40 & 0 & 7 & 0 & 37 & 1.94 & 5.20 & 1.41\\
    80 & 5 & 2 & 1 & 31 & 0.71 & 3.70 & 1.80\\
    135 & 6 & 1 & 1 & 30 & 0.47 & 3.40 & 2.07\\
    \bottomrule
  \end{tabular}
\end{table}

At the 135-skill scope and the same threshold, Top-5 blocks four of seven
cross-library candidates with no false rejection at 1.46$\times$ token cost;
Top-10 blocks six with one false rejection at 2.07$\times$; and Top-20 blocks
all seven with three false rejections at 3.31$\times$. Candidate-bootstrap
estimates give an 8.30-point decision-accuracy gain for 135-skill versus
40-skill visibility (95\% interval [1.37, 15.02]) and a 2.07$\times$ token-cost
ratio [1.93, 2.20]. These are offline audit costs, not online serving costs.

\begin{table}[H]
  \caption{Held-out tail-skill extension over 18 skills and 90 queries. Six
  static failures are repaired and two static passes regress.}
  \label{tab:app-tail-extension}
  \centering
  \scriptsize
  \begin{tabular}{lrrr}
    \toprule
    Metric & Static & \system & $\Delta$ pp\\
    \midrule
    Routing accuracy & 86.67 & 91.11 & +4.44\\
    Overall pass & 84.44 & 88.89 & +4.44\\
    Groundedness & 91.11 & 92.22 & +1.11\\
    Hallucination & 4.44 & 3.33 & -1.11\\
    \bottomrule
  \end{tabular}
\end{table}

\subsection{Subgroup and Error Analysis}

\begin{table}[H]
  \caption{Complete constraint-polarity ablation. Rates use evaluable outputs.}
  \label{tab:app-polarity}
  \centering
  \scriptsize
  \setlength{\tabcolsep}{2.2pt}
  \begin{tabular}{lrrrrrrrrr}
    \toprule
    Variant & Eval. & Pass & TRR & Unseen & HRR & NIR & OverC. & Halluc. & Calls\\
    \midrule
    Static & 5,012 & 88.63 & 12.57 & 82.59 & 1.84 & 2.07 & 0.09 & 1.36 & 2.11\\
    Positive only & 5,012 & 94.61 & 91.62 & 89.39 & 2.85 & 4.19 & 1.10 & 0.76 & 2.48\\
    Negative only & 5,026 & 95.70 & 91.36 & 92.20 & 2.95 & 2.67 & 0.36 & 0.42 & 2.34\\
    Dual sided & 5,026 & 95.38 & 95.26 & 93.13 & 3.12 & 4.74 & 0.92 & 0.40 & 2.65\\
    \bottomrule
  \end{tabular}
\end{table}

\begin{table}[H]
  \caption{Frozen-test pass rate by language group. The five-query ``other''
  group is reported for completeness but is too small for interpretation.}
  \label{tab:app-language}
  \centering
  \small
  \begin{tabular}{lrrr}
    \toprule
    Language & Queries & Static & \system\\
    \midrule
    Chinese & 246 & 79.67 & 92.68\\
    Chinese--English & 88 & 81.82 & 93.18\\
    English & 61 & 91.80 & 100.00\\
    Other & 5 & -- & --\\
    \bottomrule
  \end{tabular}
\end{table}

The static endpoint fails 72 queries. Its largest primary categories are
missing or materially incomplete answers (26), routing errors (9), URL/path
hallucinations (8), product confusion (7), and factual errors (5). \system
reduces the total to 24: eight missing-answer cases, four
retrieval-insufficiency cases, three URL/path hallucinations, two factual
errors, and two product-confusion cases remain. These are primary-error labels;
an answer may contain additional defects.

\subsection{Reproducibility Records}

Each frozen-test output retains the query identifier, semantic-family
identifier, candidate and Gold routes, skill version, raw answer, retrieved
evidence, cited URLs, blinded human labels, adjudication result, model and
retrieval configuration, search-call count, token count, latency, and
provenance identifier. Each lifecycle event additionally records the previous
library version, diagnosed failure type, proposed operation, candidate diff,
partitioned replay outcomes, admission decision, rollback or commit result,
and next version. The plotting script exports the checkpoint and matched-gate
tables as CSV before producing the vector figure, keeping the visualization
traceable to the submitted aggregate results.

\fi

\clearpage
\section*{Ethical Considerations}

This work uses anonymized technical-support queries from an industrial cloud
service. Before research use, we remove or transform direct and indirect
identifiers, including names, contact information, account and order
identifiers, instance identifiers, network addresses, credentials, and free-text
content that could reveal customer identity or infrastructure. In the current
400-query development manifest, automated identifier redaction changed 16 rows;
a subsequent pattern scan found no remaining email address, IPv4 address,
mobile number, access-key identifier, or long hexadecimal identifier. This
automated scan does not replace manual privacy review. Access to raw data is
restricted, and released artifacts will contain only data that is authorized
for publication, aggregated statistics, or a separately constructed public
benchmark. For the post-build routing-audit manifest, automated redaction changed
68 of 400 rows and a second scan additionally checked UUIDs and Unix/Windows
user-directory paths; raw trace identifiers were hashed and omitted from the
annotation workbook. This draft reports aggregate statistics and does not claim
authorization to release row-level industrial queries. Any public artifact
must undergo the applicable organizational privacy, legal, and data-governance
review before release.

Automated cloud-support answers can cause financial loss, service disruption,
privacy exposure, or security incidents when they contain incorrect billing,
account, networking, or operational instructions. The proposed regression gate
reduces but does not eliminate these risks. We therefore recommend source
verification, calibrated uncertainty, restricted execution permissions, audit
logs, and human escalation for consequential actions. Skill evolution can also
amplify traffic and annotation biases: frequently observed products may receive
better skills than low-resource products or languages. We report language
subgroups where sample sizes permit interpretation, but do not claim
traffic-weighted product or frequency-group parity. Production deployment
retains general fallback and human-review paths.

\bibliographystyle{ACM-Reference-Format}
\bibliography{references}

\end{document}